\documentclass{article}

\IfFileExists{neurips_2026.sty}%
  {\usepackage[preprint]{neurips_2026}}%
  {\usepackage[margin=1in]{geometry}\usepackage{natbib}}

\usepackage[utf8]{inputenc}
\usepackage[T1]{fontenc}
\usepackage{microtype}
\usepackage{graphicx}
\usepackage{booktabs}
\usepackage{amsmath}
\usepackage{amssymb}
\usepackage{xcolor}

\newcommand{\jpAccGain}{+0.004}
\newcommand{\jpBootN}{2000}
\newcommand{\jpBudgetBestM}{4}
\newcommand{\jpBudgetBestMae}{0.023}
\newcommand{\jpBudgetBestN}{500}
\newcommand{\jpBudgetTenMae}{0.032}

\newcommand{\jpCfMax}{0.044}
\newcommand{\jpCfMean}{0.018}
\newcommand{\jpCfPNF}{0.029}
\newcommand{\jpCfReps}{500}
\newcommand{\jpCloneBiasFull}{+0.100}
\newcommand{\jpCloneBiasHalf}{+0.045}
\newcommand{\jpCloneBiasQuarter}{+0.018}

\newcommand{\jpKappaMax}{0.962}
\newcommand{\jpMaeMSeven}{0.023}
\newcommand{\jpMaeMThree}{0.029}

\newcommand{\jpMaeNFourH}{0.026}
\newcommand{\jpMaeNOneH}{0.051}
\newcommand{\jpMaeNSixteenH}{0.013}

\newcommand{\jpMaePNinetyNFourH}{0.036}
\newcommand{\jpMaePrevLow}{0.038}
\newcommand{\jpMajAcc}{0.897}
\newcommand{\jpMajF}{0.927}
\newcommand{\jpMissedPost}{42}
\newcommand{\jpMissedSilentN}{41}
\newcommand{\jpMissedSilentPct}{97.6}
\newcommand{\jpNFaulty}{300}
\newcommand{\jpNItems}{400}
\newcommand{\jpNSilent}{175}
\newcommand{\jpOthersBiasFull}{-0.010}

\newcommand{\jpOutcomeF}{0.712}
\newcommand{\jpOutcomeSensEst}{0.639}
\newcommand{\jpOutcomeSensHi}{0.695}
\newcommand{\jpOutcomeSensLo}{0.578}
\newcommand{\jpOutcomeSensTrue}{0.613}
\newcommand{\jpOutcomeSpecEst}{0.633}
\newcommand{\jpOutcomeSpecHi}{0.714}
\newcommand{\jpOutcomeSpecLo}{0.551}
\newcommand{\jpOutcomeSpecTrue}{0.670}
\newcommand{\jpPostAcc}{0.895}
\newcommand{\jpPostF}{0.925}
\newcommand{\jpPrevBias}{-0.105}
\newcommand{\jpPrevEst}{0.645}
\newcommand{\jpPrevTrue}{0.750}
\newcommand{\jpRealMae}{0.046}
\newcommand{\jpRealMax}{0.139}
\newcommand{\jpReps}{300}

\newcommand{\jpRulesF}{0.800}
\newcommand{\jpRulesSensEst}{0.771}
\newcommand{\jpRulesSensHi}{0.825}
\newcommand{\jpRulesSensLo}{0.721}
\newcommand{\jpRulesSensTrue}{0.667}
\newcommand{\jpRulesSpecEst}{0.993}
\newcommand{\jpRulesSpecHi}{1.000}
\newcommand{\jpRulesSpecLo}{0.978}
\newcommand{\jpRulesSpecTrue}{1.000}

\newcommand{\jpSelfConsF}{0.913}
\newcommand{\jpSelfConsSensEst}{0.980}
\newcommand{\jpSelfConsSensHi}{0.996}
\newcommand{\jpSelfConsSensLo}{0.964}
\newcommand{\jpSelfConsSensTrue}{0.843}
\newcommand{\jpSelfConsSpecEst}{0.994}
\newcommand{\jpSelfConsSpecHi}{1.000}
\newcommand{\jpSelfConsSpecLo}{0.978}
\newcommand{\jpSelfConsSpecTrue}{0.990}
\newcommand{\jpSimPrevBiasFull}{-0.064}
\newcommand{\jpSourceBiasFull}{+0.100}

\newcommand{\jpStepLF}{0.852}
\newcommand{\jpStepLSensEst}{0.988}
\newcommand{\jpStepLSensHi}{1.000}
\newcommand{\jpStepLSensLo}{0.973}
\newcommand{\jpStepLSensTrue}{0.990}
\newcommand{\jpStepLSpecEst}{0.000}
\newcommand{\jpStepLSpecHi}{0.000}
\newcommand{\jpStepLSpecLo}{0.000}
\newcommand{\jpStepLSpecTrue}{0.000}

\newcommand{\jpStepQF}{0.923}
\newcommand{\jpStepQSensEst}{0.995}
\newcommand{\jpStepQSensHi}{1.000}
\newcommand{\jpStepQSensLo}{0.986}
\newcommand{\jpStepQSensTrue}{0.857}
\newcommand{\jpStepQSpecEst}{1.000}
\newcommand{\jpStepQSpecHi}{1.000}
\newcommand{\jpStepQSpecLo}{0.988}
\newcommand{\jpStepQSpecTrue}{1.000}
\newcommand{\jpZeroDetections}{0}

\definecolor{cigray}{gray}{0.45}
\newcommand{\ci}[1]{{\scriptsize\textcolor{cigray}{#1}}}
\newcommand{\judge}[1]{\texttt{#1}}

\title{Judging Without Gold: Gold-Free Estimation of\\LLM-Judge Accuracy and Its Failure Modes}

\author{%
  Hadi Mohammadi\\
  Utrecht University\\
  \texttt{h.mohammadi@uu.nl}
}

\begin{document}

\maketitle

\begin{abstract}
LLM judges are how evaluation scales, but the judges' own accuracy is usually asserted rather
than measured, because gold labels are what the judge was meant to replace. Classical
crowdsourcing offers a way out: when several judges label the same items, Dawid--Skene
estimation recovers each judge's confusion matrix, the class prevalence, and quality-weighted
labels from the disagreement pattern alone. We ask when that transfer to LLM judge panels can
be trusted. Simulations across panel sizes, item counts and prevalences show that five diverse
judges over 400 items recover sensitivity and specificity to $\pm\jpMaeNFourH$ on average, and
that under a fixed label budget, four to five diverse judges on more items beat ten judges on
fewer. On a real five-judge panel over \jpNItems{} agent trajectories whose gold labels exist
by construction, the gold-free estimates expose a flag-everything judge (estimated
specificity \jpStepLSpecEst{} against a true 0.000), rank all five judges correctly, and pin
the production-default outcome judge within 0.04. They also fail where theory predicts:
a self-consistency ensemble agrees with its base judge at $\kappa=\jpKappaMax$, and this
correlated pair inflates its own sensitivity estimates by up to $+$\jpRealMax{} while biasing
prevalence by \jpPrevBias. The real panel's estimation error exceeds all \jpCfReps{} independent
counterfactual panels with the same operating points, and simulations show the bias growing
smoothly as one judge copies another. We distill this into a short auditing protocol (check
the agreement matrix before the estimates; diversify judge families; read correlated clusters'
estimates as upper bounds) and release \textbf{judgepanel}, a tested pure-NumPy library
implementing all of it.
\end{abstract}

\section{Introduction}
\label{sec:intro}

Every serious LLM evaluation pipeline now contains a judge: a model that decides whether an
answer is correct, a trajectory is faulty, a response is harmful. The judge exists because human
labels do not scale. The same fact means the judge's own error rates are rarely measured. In
practice a judge is validated once, on a small hand-labelled set that may not resemble
deployment traffic, and then trusted indefinitely. When the judge is wrong, every metric
downstream of it is wrong in a way nobody can see.

There is a classical answer to this problem. When several unreliable annotators
label the same items, the pattern of their disagreements identifies who is reliable:
\citet{dawid1979observer} showed that a latent-class model fitted by EM jointly recovers each
annotator's confusion matrix, the class prevalence, and a posterior over every item's true
label, with no gold labels required. Four decades of crowdsourcing research refined this model
\citep{whitehill2009whose,raykar2010learning,hovy2013learning,zhang2014spectral,passonneau2014benefits},
and its assumptions are well understood. LLM judge panels look like a textbook use case: several
imperfect labelers, the same items, no gold. Panels of LLM judges are already used for
\emph{aggregation} \citep{verga2024replacing}. What is less examined is using the panel to
\emph{audit itself}: to estimate each judge's sensitivity and specificity with no reference
labels at all, and to know when those estimates can be believed.

That last clause is the paper. LLM judges violate the model's central assumption (conditional
independence given the true label) in ways human crowds usually do not: panels reuse the same
base model at different temperatures, ensemble a judge with itself (self-consistency), share
training data, and share blind spots on items that are hard for every model at once
\citep{kohli2026nine}. We quantify what that does to the estimates, on both synthetic panels
where correlation is dialled in directly and a real panel where the truth is known by
construction.

\textbf{Contributions.}
(1)~A transfer study of Dawid--Skene estimation to LLM judge panels, validated on a real
five-judge panel over \jpNItems{} agent trajectories from a public fault-injection study
\citep{trajectoryjudge2026}, where every estimate can be scored against gold labels that exist
by construction and were never shown to the fit.
(2)~A quantified account of the correlated-judge failure mode: on the real panel a
self-consistency ensemble and its base judge (agreement $\kappa=\jpKappaMax$) inflate their own
sensitivity estimates by up to $+$\jpRealMax, and the panel's overall estimation error exceeds
every one of \jpCfReps{} counterfactual panels with identical operating points but independent
errors. In simulation, the bias grows smoothly with copy probability, reaching
$\jpCloneBiasFull$ for a perfect copy.
(3)~Design guidance from a simulation grid over panel size, item count, prevalence and label
budget: error decays roughly as $1/\sqrt{n}$, and under a fixed budget four to five diverse judges
dominate larger redundant panels.
(4)~\textbf{judgepanel}, a pure-NumPy library with deterministic fits, bootstrap confidence
intervals, agreement diagnostics, and simulators. Every number in this paper regenerates from
committed data with no model calls.

\section{Related work}
\label{sec:related}

\textbf{Aggregating noisy annotators.} \citet{dawid1979observer} introduced confusion-matrix
estimation by EM. Successors added item difficulty \citep{whitehill2009whose}, annotator priors
and learning-from-crowds \citep{raykar2010learning}, spammer detection \citep{hovy2013learning},
spectral initialisation with optimality guarantees \citep{zhang2014spectral}, and probabilistic
programming treatments \citep{passonneau2014benefits}. Repeated labeling improves data quality
even with noisy workers \citep{sheng2008get}. Data programming aggregates noisy labeling
functions under a similar independence assumption \citep{ratner2016data}. We bring this machinery, unchanged, to LLM judges. The estimator is not new; the contribution is measuring where it holds and where it breaks.

\textbf{LLM judges and their reliability.} LLM-as-judge is standard practice
\citep{zheng2023judging,gu2024survey}, with documented biases: position and verbosity effects
\citep{wang2023fair,zeng2024llmbar}, self-preference \citep{panickssery2024self}, and systematic
disagreement with humans \citep{thakur2024judging}. Audits of LLM annotation reliability
against human labels take the same shape \citep{mohammadi2025assessing,mohammadi2026let}.
These audits assume a reference (human labels or constructed perturbations). Without one,
judge-based metrics can diverge: for DPO-tuned models, LLM-judge faithfulness scores rose more
than fourfold with model scale while an NLI faithfulness metric stayed flat
\citep{mohammadi2025evaluating}, and nothing in the scores alone says which to believe. The
closest label-free signal we know of is peer agreement among model judges, which tracked
survey-based alignment ($r=0.74$ on the World Values Survey) \citep{mohammadi2026evalmoraal}. Our setting goes further and asks what the panel can learn about each of its judges.

\textbf{Panels of LLM judges.} \citet{verga2024replacing} aggregate diverse judges by voting to
reduce cost and bias. Concurrent work is converging on the correlation problem from the
aggregation side: \citet{kohli2026nine} show nine frontier judges carry roughly two effective
votes because their errors correlate; \citet{zhao2026care} model shared confounders explicitly;
\citet{li2026calibrate} calibrate panels label-efficiently rather than curating judges;
\citet{xu2026judgeaware} jointly estimate item ranking and judge reliability for pairwise
comparisons. We ask whether the \emph{per-judge accuracy estimates} (the audit one would act on) survive correlation, a different question from whether the \emph{aggregate} is accurate, measured
against construction-time gold on a real panel.

\section{Setup: the model, the estimator, and what it assumes}
\label{sec:setup}

A panel is $m$ judges labeling $n$ items with classes $\{1,\dots,K\}$ (here $K=2$:
\emph{clean} vs.\ \emph{faulty}). Item $i$ has a latent true class $z_i$ with prevalence
$\pi_k=P(z_i=k)$; judge $j$ has a confusion matrix $\Theta^{(j)}_{k\ell}=P(y_{ij}=\ell \mid
z_i=k)$; labels are conditionally independent across judges given $z_i$. EM alternates a
posterior over $z_i$ (E-step) with re-estimating $(\pi,\Theta)$ from those posteriors (M-step).
For binary panels we report each judge's sensitivity $\Theta^{(j)}_{11}$ and specificity
$\Theta^{(j)}_{00}$.

Our implementation makes four choices that matter for reproducibility. The posterior is
initialised from soft majority votes, anchoring the latent classes to the observed label names;
a Laplace pseudo-count ($0.01$) keeps probabilities finite; the fit is deterministic (same
panel, same result, byte for byte); and a mirror-solution guard relabels classes if the fitted
panel is worse than chance on average, warning loudly. Uncertainty comes from an item-level
bootstrap (\jpBootN{} resamples, percentile intervals): the intervals describe sampling noise
\emph{under the model}, and are only as trustworthy as its assumptions.

Two assumptions carry all the weight. \emph{Identifiability}: with fewer than three judges the
model is weakly identified, and a panel that is wrong on average is indistinguishable from a
correct panel with renamed labels. No estimator escapes this without gold.
\emph{Conditional independence}: judges must err independently given the truth. Human crowds
approximate this, but LLM panels often do not, and \S\ref{sec:real} measures the consequence.
Everything is released as \textbf{judgepanel} (52 tests, hand-computed checks, seeded recovery
sims; artifact in \S\ref{sec:repro}).

\section{Simulations: how much panel do you need?}
\label{sec:sims}

\begin{figure}[t]
  \centering
  \begin{minipage}[t]{0.48\textwidth}
    \centering
    \includegraphics[width=\linewidth]{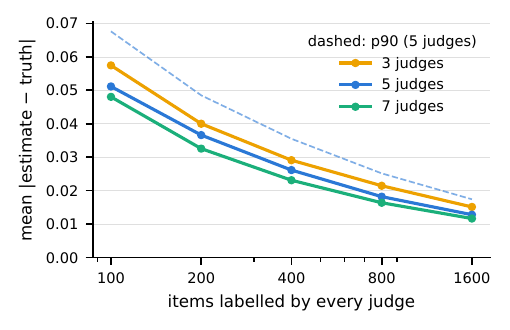}
  \end{minipage}\hfill
  \begin{minipage}[t]{0.48\textwidth}
    \centering
    \includegraphics[width=\linewidth]{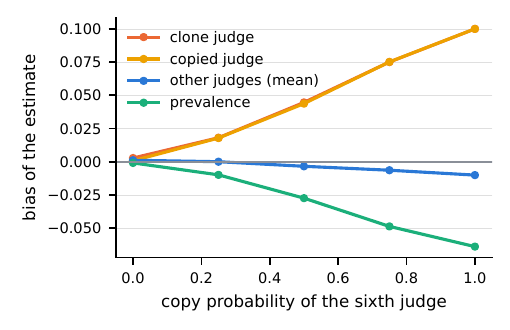}
  \end{minipage}
  \caption{\textbf{Left: recovery.} Mean absolute error of gold-free sensitivity/specificity
  estimates vs.\ items per judge, for panels of 3/5/7 diverse judges at prevalence $0.3$
  (\jpReps{} replicates per point; dashed: p90 for 5 judges). \textbf{Right: correlation bias.}
  A sixth judge copies the panel's strongest judge with probability $c$: the clone's and the
  copied judge's estimated sensitivities inflate smoothly with $c$, prevalence deflates, and
  bystander judges stay nearly unbiased ($n{=}400$, prevalence $0.75$).}
  \label{fig:sims}
\end{figure}

\textbf{Recovery under independence.} We simulate binary panels from five diverse operating
points (sensitivities $0.60$--$0.95$, specificities $0.60$--$0.95$), varying judges
$m\in\{3,5,7\}$, items $n\in\{100,\dots,1600\}$ and prevalence $\{0.1,0.3,0.5\}$, with
\jpReps{} replicates per cell (Appendix~\ref{app:grids} has the full grid).
Figure~\ref{fig:sims} (left) shows the mean absolute estimation error at prevalence $0.3$:
with five judges it falls from \jpMaeNOneH{} at $n{=}100$ to \jpMaeNFourH{} at $n{=}400$ and
\jpMaeNSixteenH{} at $n{=}1600$ (close to $1/\sqrt{n}$ decay), with the p90 at $n{=}400$ at
\jpMaePNinetyNFourH. More judges help at fixed $n$ (three judges: \jpMaeMThree{}; seven:
\jpMaeMSeven{} at $n{=}400$), and rare-positive regimes are harder (prevalence $0.1$:
\jpMaePrevLow{} at $n{=}400$) because few positive items inform each sensitivity. As a rule of
thumb: \emph{a few hundred items and at least five diverse judges put typical estimates within
a few points of truth, if judges err independently.}

\textbf{A fixed label budget favours items over judges.} Holding $m\times n = 2{,}000$ labels
fixed, error is minimised at \jpBudgetBestM{} judges $\times$ \jpBudgetBestN{} items
(\jpBudgetBestMae) and grows to \jpBudgetTenMae{} at ten judges $\times$ 200 items
(Appendix~\ref{app:budget}). Once the panel is diverse enough to identify the latent class,
additional judges buy less than additional items.

\textbf{Correlation poisons the estimates smoothly.} We then break the independence assumption
deliberately: a sixth judge copies the strongest judge's label with probability $c$, otherwise
judging independently at the same operating point. Figure~\ref{fig:sims} (right) shows the
estimated sensitivity of the clone inflating by \jpCloneBiasQuarter{} at $c{=}0.25$,
\jpCloneBiasHalf{} at $c{=}0.5$, and \jpCloneBiasFull{} at a perfect copy, with the copied
judge dragged along ($\jpSourceBiasFull$ at $c{=}1$) while the other judges' estimates barely
move ($\jpOthersBiasFull$). Estimated prevalence deflates by \jpSimPrevBiasFull. The mechanism
is transparent: EM treats agreement as evidence of correctness, so a duplicated voice counts
twice, and items only the duplicated pair flags drift toward their verdict. There is no cliff
and no warning from the likelihood. Only the agreement matrix reveals it.

\section{A real panel with construction-time gold}
\label{sec:real}

\begin{table}[t]
  \caption{Gold-free estimates vs.\ construction-time truth on the real five-judge panel
  (\jpNItems{} agent trajectories). Brackets: 95\% bootstrap intervals (\jpBootN{} resamples).
  The correlated pair is marked $^{\dagger}$. Its estimates are inflated (\S\ref{sec:findings}).
  Estimated prevalence \jpPrevEst{} vs.\ true \jpPrevTrue.}
  \label{tab:real}
  \centering
  \small
  \begin{tabular}{lcccccc}
    \toprule
    & \multicolumn{2}{c}{sensitivity} & \multicolumn{2}{c}{specificity} & \\
    \cmidrule(lr){2-3}\cmidrule(lr){4-5}
    judge & estimate & true & estimate & true & F1 \\
    \midrule
    \judge{rules} & \jpRulesSensEst\ \ci{[\jpRulesSensLo, \jpRulesSensHi]} & \jpRulesSensTrue
      & \jpRulesSpecEst\ \ci{[\jpRulesSpecLo, \jpRulesSpecHi]} & \jpRulesSpecTrue & \jpRulesF \\
    \judge{outcome (14B)} & \jpOutcomeSensEst\ \ci{[\jpOutcomeSensLo, \jpOutcomeSensHi]} & \jpOutcomeSensTrue
      & \jpOutcomeSpecEst\ \ci{[\jpOutcomeSpecLo, \jpOutcomeSpecHi]} & \jpOutcomeSpecTrue & \jpOutcomeF \\
    \judge{step (14B)}$^{\dagger}$ & \jpStepQSensEst\ \ci{[\jpStepQSensLo, \jpStepQSensHi]} & \jpStepQSensTrue
      & \jpStepQSpecEst\ \ci{[\jpStepQSpecLo, \jpStepQSpecHi]} & \jpStepQSpecTrue & \jpStepQF \\
    \judge{step (8B)} & \jpStepLSensEst\ \ci{[\jpStepLSensLo, \jpStepLSensHi]} & \jpStepLSensTrue
      & \jpStepLSpecEst\ \ci{[\jpStepLSpecLo, \jpStepLSpecHi]} & \jpStepLSpecTrue & \jpStepLF \\
    \judge{selfcons k=3 (14B)}$^{\dagger}$ & \jpSelfConsSensEst\ \ci{[\jpSelfConsSensLo, \jpSelfConsSensHi]} & \jpSelfConsSensTrue
      & \jpSelfConsSpecEst\ \ci{[\jpSelfConsSpecLo, \jpSelfConsSpecHi]} & \jpSelfConsSpecTrue & \jpSelfConsF \\
    \midrule
    posterior aggregation & \multicolumn{4}{c}{accuracy \jpPostAcc} & \jpPostF \\
    majority vote & \multicolumn{4}{c}{accuracy \jpMajAcc} & \jpMajF \\
    \bottomrule
  \end{tabular}
\end{table}

\textbf{The panel.} The trajectory-judge study \citep{trajectoryjudge2026} released verdicts
from five judges over the same \jpNItems{} tool-using agent trajectories: a deterministic
rule checker (\judge{rules}), an outcome-only judge and a step-rubric judge on Qwen2.5-14B
\citep{qwen2025qwen}, the same step rubric on Llama-3.1-8B \citep{dubey2024llama}, and a
$k{=}3$ self-consistency vote \citep{wang2023selfconsistency} of the 14B step judge. Because
faults were \emph{injected by construction}, every trajectory carries a gold label the judges
never produced, an unusually clean testbed for gold-free estimation: fit on verdicts alone,
then unblind. \jpNFaulty{} of \jpNItems{} trajectories are faulty; \jpNSilent{} of those are
\emph{silent} (the final answer survived the fault).

Table~\ref{tab:real} and Figure~\ref{fig:real} give the headline, and they support three findings.

\subsection{What the estimates get right, and where they lie}
\label{sec:findings}

\textbf{Finding 1: spammers exposed, ranking right, workhorse calibrated.} The 8B judge flags
nearly everything, and its estimated specificity is \jpStepLSpecEst{} against a true
\jpStepLSpecTrue: identified exactly, from disagreement alone. The quality ranking of all five
judges is correct, and the production-default outcome judge is estimated within $0.04$
(sensitivity \jpOutcomeSensEst{} vs.\ \jpOutcomeSensTrue; specificity \jpOutcomeSpecEst{} vs.\
\jpOutcomeSpecTrue). An eyeballed audit of this panel gets the same answer the gold labels give.

\begin{figure}[t]
  \centering
  \includegraphics[width=\textwidth]{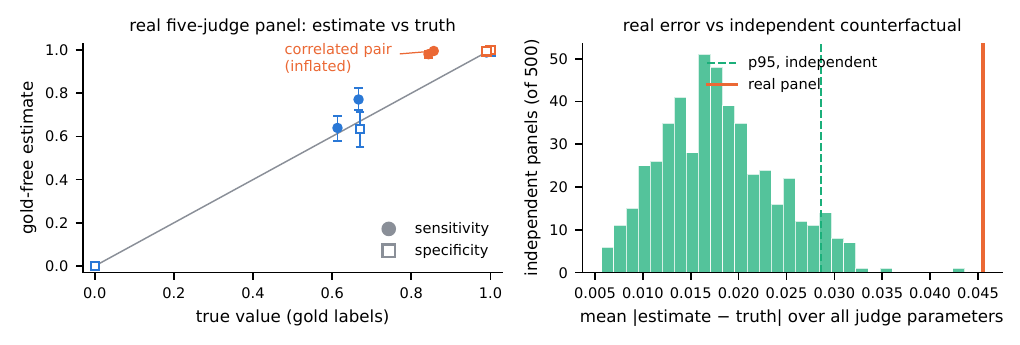}
  \caption{\textbf{Left:} gold-free estimates vs.\ truth for all ten judge parameters
  (circles: sensitivity; squares: specificity; whiskers: 95\% bootstrap intervals). Most sit on
  the diagonal (including the spammer's specificity at the origin), while the correlated
  pair's sensitivities (orange) float above it. \textbf{Right:} mean estimation error of
  \jpCfReps{} simulated panels with the same operating points but independent errors. The real
  panel (orange line) lies beyond every one of them.}
  \label{fig:real}
\end{figure}

\textbf{Finding 2: the correlated pair audits itself too kindly.} Self-consistency is the step
judge sampled three times, and their verdicts agree at $\kappa=\jpKappaMax$ (full agreement
matrix in Appendix~\ref{app:kappa}). The model, which reads agreement as accuracy, duly awards
the pair sensitivities of \jpStepQSensEst{} and \jpSelfConsSensEst{} against true values of
\jpStepQSensTrue{} and \jpSelfConsSensTrue: inflation of up to $+$\jpRealMax, far outside the
bootstrap intervals, the signature Figure~\ref{fig:sims} (right) predicts. Prevalence
is dragged to \jpPrevEst{} against a true \jpPrevTrue{} (\jpPrevBias): faults the pair jointly
misses are relabelled clean. To attribute the damage, we simulate \jpCfReps{} counterfactual
panels with the \emph{same} five operating points but independent errors: their mean estimation
error is \jpCfMean{} (p95 \jpCfPNF, worst \jpCfMax); the real panel's is \jpRealMae, beyond
all \jpCfReps{} counterfactuals (Figure~\ref{fig:real}, right). Independence, not sample size,
is what fails here. The bootstrap intervals, which assume the model, are narrow and wrong.

\textbf{Finding 3: aggregation cannot buy back a shared blind spot.} Posterior aggregation
(accuracy \jpPostAcc) and majority vote (\jpMajAcc) tie on this panel. Of the \jpMissedPost{}
faulty trajectories the posterior labels clean, \jpMissedSilentN{} are silent
faults, \jpMissedSilentPct\% of the misses. Weighted aggregation beats majority when judge
quality is \emph{uneven} (our simulations show a \jpAccGain{} mean accuracy gain even in
diverse independent panels, and the library's uneven-panel tests show larger gaps); it cannot
recover items on which every credible judge errs together. The panel's collective blind spot is
a property of the judges, not of the aggregator.

\section{An auditing protocol}
\label{sec:protocol}

The results compress into a protocol we would actually run before trusting a judge panel:

\begin{enumerate}\itemsep2pt
  \item \textbf{Agreement first.} Compute the pairwise $\kappa$ matrix. Clusters above
  ${\sim}0.8$ are one effective judge; expect their gold-free estimates to be inflated upper
  bounds, and either merge them or discount them.
  \item \textbf{Diversify families, not samples.} Ensembles of one judge (self-consistency,
  temperature resamples) add correlated votes: fine for stabilising \emph{labels}, poisonous
  for \emph{auditing}. Prefer different base models, prompts, and modalities (rules beside
  LLMs).
  \item \textbf{Size the panel by simulation.} A few hundred shared items and $\geq$ 3--5
  diverse judges gives point estimates within a few points under independence
  (Figure~\ref{fig:sims}). Rare-positive tasks need more. The library's simulator takes
  expected operating points and returns the error to expect.
  \item \textbf{Read the intervals as conditional.} Bootstrap intervals quantify sampling
  noise under the model. They do not cover correlation bias, the one failure mode LLM panels
  most reliably have.
  \item \textbf{Keep one uncorrelated anchor.} A deterministic rule checker or a small
  hand-labelled probe set breaks ties the model cannot: it bounds prevalence and catches the
  panel-wide blind spot that no gold-free method can see (Finding 3).
\end{enumerate}

\noindent When a small labelled probe set exists, a per-judge audit against it
\citep{judgekit2026} complements this protocol: the probe checks the judges directly, and
the gold-free fit extends that check to the unlabelled pool.

\section{Limitations}
\label{sec:limitations}

We study binary verdicts. The library supports $K$ classes but the failure-mode analysis here
is binary. The real validation is one panel from one agent-evaluation environment: an
unusually favourable case (construction-time gold) but a single point;
correlation structure elsewhere will differ. We deliberately fit vanilla Dawid--Skene:
correlation-aware models \citep{zhao2026care}, item-difficulty models \citep{whitehill2009whose},
and spectral initialisations \citep{zhang2014spectral} may resist Finding 2's bias, and our
committed panel is a ready benchmark for them. Estimates, intervals and simulations all
condition on the panel's items resembling deployment traffic, which no offline method can
guarantee.

\section{Reproducibility}
\label{sec:repro}

Every number and figure regenerates offline from committed verdicts and seeds: the library
(52 tests), the panel data with provenance, and the analysis pipeline are in the library
repository at \texttt{https://github.com/mohammadi-hadi/judgepanel}. The real-panel verdicts originate
from the public trajectory-judge release \citep{trajectoryjudge2026}. Fits are deterministic and simulation seeds are fixed, and the numbers in this PDF are generated macros, so prose cannot
drift from data.

\bibliographystyle{plainnat}
\bibliography{refs}

\appendix
\section{Estimation details}
\label{app:em}

\textbf{EM.} With labels $y_{ij}$ (missing entries allowed), the E-step computes
$T_{ik} \propto \pi_k \prod_{j\,:\,y_{ij}\text{ obs}} \Theta^{(j)}_{k,y_{ij}}$ in log space;
the M-step re-estimates $\pi_k = \big(\sum_i T_{ik} + \alpha\big)/(n + K\alpha)$ and
$\Theta^{(j)}_{k\ell} = \big(\sum_{i} T_{ik}\,\mathbf{1}[y_{ij}{=}\ell] + \alpha\big) \big/
\big(\sum_{i\,:\,y_{ij}\text{ obs}} T_{ik} + K\alpha\big)$ with Laplace pseudo-count
$\alpha=0.01$. Convergence is declared when the total log-likelihood changes by less than
$10^{-7}$ per item; the real-panel fit converges in under 100 iterations.

\textbf{Initialisation and label switching.} The posterior is initialised from soft majority
votes ($T_{ik}$ proportional to the votes item $i$ received for class $k$), which anchors the
latent classes to the observed label vocabulary. The mirror solution (every confusion matrix
transposed, prevalence flipped) has identical likelihood; if a converged binary fit is worse
than chance on average (mean confusion diagonal below $0.5$), the implementation relabels the
classes and warns. A panel whose judges are genuinely wrong on average cannot be distinguished
from that mirror without external information; this is a property of the problem, not the
algorithm.

\textbf{Bootstrap.} Intervals resample items with replacement (\jpBootN{} replicates), refit
end-to-end, and take percentile intervals per parameter. Warnings raised inside replicate fits
are suppressed. As \S\ref{sec:findings} shows, these intervals inherit the independence
assumption: on the real panel they are narrow and, for the correlated pair, wrong.

\textbf{Determinism.} Fits contain no randomness; simulations and the bootstrap use fixed
seeds (base seed 20260905). Re-running the pipeline reproduces every JSON byte-for-byte.

\section{Full recovery grid}
\label{app:grids}

Table~\ref{tab:grid} reports the complete simulation grid behind
Figure~\ref{fig:sims}~(left): mean and 90th-percentile absolute error of the gold-free
sensitivity/specificity estimates, and the mean absolute prevalence error, for every
combination of panel size, item count and prevalence (\jpReps{} replicates each; judge
operating points cycle through the archetype list in \S\ref{sec:sims}).

\begin{table}[h]
  \caption{Recovery error across the full grid.}
  \label{tab:grid}
  \centering
  \scriptsize
  \setlength{\tabcolsep}{4.5pt}
\begin{tabular}{cccccc}
\toprule
judges & prevalence & items & MAE (mean) & MAE (p90) & prevalence err.\ \\
\midrule
3 & 0.1 & 100 & 0.086 & 0.133 & 0.030 \\
3 & 0.1 & 200 & 0.065 & 0.104 & 0.022 \\
3 & 0.1 & 400 & 0.047 & 0.070 & 0.014 \\
3 & 0.1 & 800 & 0.034 & 0.052 & 0.010 \\
3 & 0.1 & 1600 & 0.025 & 0.037 & 0.008 \\
3 & 0.3 & 100 & 0.057 & 0.083 & 0.035 \\
3 & 0.3 & 200 & 0.040 & 0.057 & 0.025 \\
3 & 0.3 & 400 & 0.029 & 0.044 & 0.018 \\
3 & 0.3 & 800 & 0.021 & 0.032 & 0.013 \\
3 & 0.3 & 1600 & 0.015 & 0.022 & 0.010 \\
3 & 0.5 & 100 & 0.052 & 0.076 & 0.037 \\
3 & 0.5 & 200 & 0.039 & 0.057 & 0.028 \\
3 & 0.5 & 400 & 0.027 & 0.041 & 0.020 \\
3 & 0.5 & 800 & 0.020 & 0.028 & 0.015 \\
3 & 0.5 & 1600 & 0.014 & 0.021 & 0.011 \\
5 & 0.1 & 100 & 0.084 & 0.125 & 0.027 \\
5 & 0.1 & 200 & 0.057 & 0.081 & 0.015 \\
5 & 0.1 & 400 & 0.038 & 0.052 & 0.010 \\
5 & 0.1 & 800 & 0.028 & 0.039 & 0.007 \\
5 & 0.1 & 1600 & 0.020 & 0.028 & 0.005 \\
5 & 0.3 & 100 & 0.051 & 0.068 & 0.023 \\
5 & 0.3 & 200 & 0.037 & 0.048 & 0.017 \\
5 & 0.3 & 400 & 0.026 & 0.036 & 0.011 \\
5 & 0.3 & 800 & 0.018 & 0.025 & 0.008 \\
5 & 0.3 & 1600 & 0.013 & 0.017 & 0.005 \\
5 & 0.5 & 100 & 0.048 & 0.065 & 0.027 \\
5 & 0.5 & 200 & 0.033 & 0.043 & 0.018 \\
5 & 0.5 & 400 & 0.024 & 0.032 & 0.012 \\
5 & 0.5 & 800 & 0.017 & 0.022 & 0.008 \\
5 & 0.5 & 1600 & 0.012 & 0.016 & 0.006 \\
7 & 0.1 & 100 & 0.071 & 0.094 & 0.011 \\
7 & 0.1 & 200 & 0.050 & 0.065 & 0.008 \\
7 & 0.1 & 400 & 0.034 & 0.045 & 0.005 \\
7 & 0.1 & 800 & 0.024 & 0.031 & 0.003 \\
7 & 0.1 & 1600 & 0.017 & 0.022 & 0.002 \\
7 & 0.3 & 100 & 0.048 & 0.060 & 0.013 \\
7 & 0.3 & 200 & 0.033 & 0.041 & 0.009 \\
7 & 0.3 & 400 & 0.023 & 0.030 & 0.006 \\
7 & 0.3 & 800 & 0.016 & 0.021 & 0.005 \\
7 & 0.3 & 1600 & 0.012 & 0.015 & 0.003 \\
7 & 0.5 & 100 & 0.043 & 0.055 & 0.013 \\
7 & 0.5 & 200 & 0.031 & 0.040 & 0.009 \\
7 & 0.5 & 400 & 0.021 & 0.027 & 0.007 \\
7 & 0.5 & 800 & 0.015 & 0.020 & 0.004 \\
7 & 0.5 & 1600 & 0.011 & 0.014 & 0.003 \\
\bottomrule
\end{tabular}

\end{table}

\section{The label-budget tradeoff}
\label{app:budget}

\begin{figure}[h]
  \centering
  \includegraphics[width=0.55\textwidth]{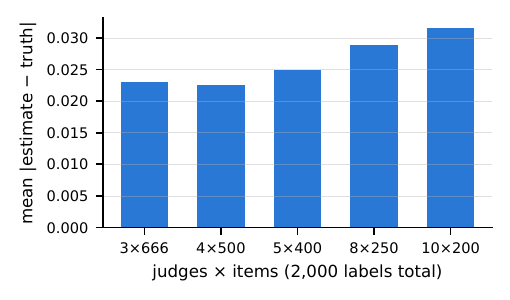}
  \caption{Fixed-budget comparison of panel shapes.}
  \label{fig:budget}
\end{figure}

Holding the total label budget at $2{,}000$ (judges $\times$ items), Table~\ref{tab:budget}
and Figure~\ref{fig:budget} compare panel shapes at prevalence $0.3$. Three to five diverse
judges on more items dominate; past five judges, marginal identifiability gains no longer pay
for the items they cost.

\begin{table}[h]
  \caption{Estimation error at a fixed budget of 2{,}000 labels.}
  \label{tab:budget}
  \centering
  \small
\begin{tabular}{cccc}
\toprule
judges & items & MAE (mean) & MAE (p90) \\
\midrule
3 & 666 & 0.023 & 0.035 \\
4 & 500 & 0.023 & 0.032 \\
5 & 400 & 0.025 & 0.034 \\
8 & 250 & 0.029 & 0.036 \\
10 & 200 & 0.032 & 0.039 \\
\bottomrule
\end{tabular}

\end{table}

\section{Real-panel agreement structure}
\label{app:kappa}

\begin{figure}[h]
  \centering
  \includegraphics[width=0.6\textwidth]{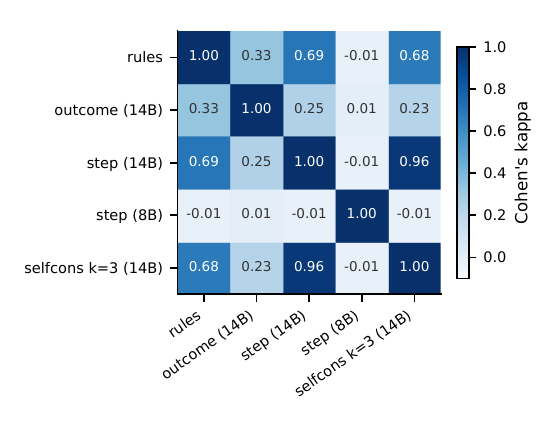}
  \caption{Pairwise Cohen's $\kappa$ on the real panel.}
  \label{fig:kappa}
\end{figure}

Figure~\ref{fig:kappa} shows pairwise Cohen's $\kappa$ between the five judges' verdicts. The
step judge and its self-consistency ensemble form the $\kappa=\jpKappaMax$ cluster driving
Finding 2. The 8B judge's near-zero $\kappa$ with everyone is the signature of a constant
labeler ($\kappa$ is chance-corrected, and it flags almost everything). The rules checker and
the 14B step judge agree substantially ($\kappa=0.695$) because both catch the mechanically
detectable faults; this milder correlation also contributes to the rules checker's inflated
sensitivity estimate (\jpRulesSensEst{} vs.\ true \jpRulesSensTrue).

\section{Panel data}
\label{app:data}

The verdicts are the public raw output of the trajectory-judge study
\citep{trajectoryjudge2026}: five judges $\times$ \jpNItems{} tool-using support-desk
trajectories, of which \jpNFaulty{} contain exactly one injected fault at a known step and
\jpNSilent{} of those are silent (the customer-visible outcome survived). Judge verdicts are
the binary \texttt{faulty} field; gold labels come from the injection record and were used
only after fitting. The copied files and their checksums are listed in the artifact's
\texttt{data/PROVENANCE.md}. Of the \jpNFaulty{} faulty trajectories, \jpZeroDetections{}
received zero detections from the whole panel (the 8B judge flags nearly everything), which is
why the posterior's \jpMissedPost{} misses are a property of \emph{weighted} credibility: the
model has learned that the only judges flagging those items have no specificity, and
discounts them.

\end{document}